\documentclass{article}
\usepackage[preprint]{colm2026_conference}

\usepackage{iftex}
\ifXeTeX
\usepackage[no-math]{fontspec}
\fi
\usepackage{microtype}
\usepackage{hyperref}
\usepackage{url}
\usepackage{booktabs}
\usepackage{array}
\usepackage{amsmath}
\usepackage{xcolor}
\usepackage{tikz}
\usetikzlibrary{arrows.meta,positioning,fit,calc,decorations.pathreplacing,shapes.geometric}
\usepackage{pgfplots}
\pgfplotsset{compat=1.18}
\definecolor{darkblue}{rgb}{0, 0, 0.5}
\hypersetup{colorlinks=true, citecolor=darkblue, linkcolor=darkblue, urlcolor=darkblue}
\usepackage{paxa}   %

\newcommand{\modelbadge}{\linkbadge{https://huggingface.co/paxalabs/paxa-poopeyasr-50m}{figures/hf-logo}{Paxa PoopeyASR-50M}{huggingface.co/paxalabs/paxa-poopeyasr-50m}}
\definecolor{phmark}{HTML}{FBEFC4}
\newcommand{\ph}[1]{#1}   %
\newcommand{\best}[1]{\textbf{#1}}
\newcommand{\lowerbetter}{\,$\downarrow$}\newcommand{\higherbetter}{\,$\uparrow$}

\newcommand{\oCerN}{13.38}\newcommand{\oSpdN}{268}
\newcommand{\oSpdSN}{121}
\newcommand{\oCerQN}{13.38}\newcommand{\oSpdQN}{582}
\newcommand{\oCerQSN}{13.87}\newcommand{\oSpdQSN}{302}
\newcommand{\oPathMineN}{110}\newcommand{\oCpuScaleN}{0.6762}
\newcommand{\oGpuHalf}{\ph{1{,}667}}\newcommand{\oGpuRatio}{\ph{2.3}}
\newcommand{\oCer}{\ph{\oCerN}}
\newcommand{\oCerQ}{\ph{\oCerQN}}
\newcommand{\oCerQS}{\ph{\oCerQSN}}
\newcommand{\oPathMine}{\ph{\oPathMineN}}
\newcommand{\oSpdRatio}{\ph{2.4}}\newcommand{\oSpdRatioQ}{\ph{5.3}}   %
\newcommand{\oSpdB}{\ph{181}}\newcommand{\oSpdQB}{\ph{394}}
\newcommand{\oGFleursN}{7.4}\newcommand{\oGTvN}{5.3}
\newcommand{\oGCloseN}{16.6}\newcommand{\oGFarN}{45.5}
\newcommand{\oEnFleurs}{\ph{18.6}}\newcommand{\oEnFleursS}{\ph{20.4}}
\newcommand{\oLsClean}{\ph{10.4}}\newcommand{\oLsOther}{\ph{19.8}}
\newcommand{\oLsCleanS}{\ph{11.1}}\newcommand{\oLsOtherS}{\ph{21.5}}
\newcommand{\oVox}{\ph{15.9}}\newcommand{\oVoxS}{\ph{16.8}}
\newcommand{\oVoxW}{\ph{14.6}}
\newcommand{\oEnFleursW}{\ph{18.6}}\newcommand{\oLsCleanW}{\ph{10.4}}\newcommand{\oLsOtherW}{\ph{19.7}}
\newcommand{\oCsTv}{\ph{5.9}}\newcommand{\oCsFleurs}{\ph{12.6}}\newcommand{\oCsClose}{\ph{20.8}}\newcommand{\oCsFar}{\ph{51.0}}
\newcommand{\oGFleurs}{\ph{\oGFleursN}}\newcommand{\oGClose}{\ph{\oGCloseN}}\newcommand{\oGFar}{\ph{\oGFarN}}
\newcommand{\oTv}{\ph{\oGTvN}}
\newcommand{\oStageMain}{\ph{15.30}}\newcommand{\oStageFinish}{\ph{13.85}}
\newcommand{\oHoursAll}{164{,}609}
\pgfmathsetmacro{\oTimeN}{3600/(\oSpdN*\oCpuScaleN)}\pgfmathsetmacro{\oTimeSN}{3600/(\oSpdSN*\oCpuScaleN)}
\pgfmathsetmacro{\oTimeQN}{3600/(\oSpdQN*\oCpuScaleN)}\pgfmathsetmacro{\oTimeQSN}{3600/(\oSpdQSN*\oCpuScaleN)}
\newcommand{\oTimeQ}{\ph{\pgfmathprintnumber[fixed,zerofill,precision=1]{\oTimeQN}}}
\newcommand{\oTimeQS}{\ph{\pgfmathprintnumber[fixed,zerofill,precision=1]{\oTimeQSN}}}
\definecolor{ours}{HTML}{E0654A}   %
\tikzset{lbx/.style={draw=black!75, line width=0.7pt, fill=white, font=\sffamily\bfseries\scriptsize,
  inner sep=1pt, minimum size=8pt},
  hlab/.style={font=\tiny\itshape, text=black!65, anchor=south, align=center},
  pdot/.style={circle, draw=black!70, line width=0.6pt, fill=white, inner sep=0pt, minimum size=4.2pt}}
\pgfdeclareplotmark{fstar}{\node[star, star points=5, star point ratio=2.4, draw=black, fill=ours,
  line width=0.4pt, inner sep=0pt, minimum size=11pt]{};}
\pgfdeclareplotmark{fstarq}{\node[star, star points=5, star point ratio=2.4, draw=ours, fill=white,
  line width=1pt, inner sep=0pt, minimum size=10pt]{};}
\newcommand{\lbox}[1]{\tikz[baseline=(b.base)]\node[draw=black!75, line width=0.6pt,
  font=\sffamily\bfseries\tiny, inner sep=0.6pt, minimum size=6.4pt](b){#1};}
\newcommand{\ostar}{\tikz[baseline=-0.7ex]\node[star, star points=5, star point ratio=2.4,
  draw=black, fill=ours, line width=0.3pt, inner sep=0pt, minimum size=7pt]{};}
\newcommand{\ostarq}{\tikz[baseline=-0.7ex]\node[star, star points=5, star point ratio=2.4,
  draw=ours, fill=white, line width=0.7pt, inner sep=0pt, minimum size=6.6pt]{};}

\newcommand{\modelname}{Paxa PoopeyASR}
\newcommand{\licence}{CC BY-SA 4.0}
\newcommand{\codelicence}{Apache 2.0}

\newcommand{\nServed}{50.5M}
\newcommand{\nFrameNet}{14.2M}
\newcommand{\nBody}{31.8M}
\newcommand{\nLetters}{1.75M}
\newcommand{\nPool}{0.8M}
\newcommand{\nFront}{0.69M}
\newcommand{\nCut}{1.31M}
\newcommand{\gflopWhole}{2.0}
\newcommand{\gflopStream}{5.1}
\newcommand{\slotRate}{4.4}

\let\colmparagraph\paragraph
\renewcommand{\paragraph}[1]{\colmparagraph{\textbf{#1}}}



\newcommand{\bBestOpenName}{VISAI OpenSpeech}
\newcommand{\bBestOpenParams}{337M}
\newcommand{\bBestOpenIndex}{13.48}
\newcommand{\bOursIndex}{13.33}
\newcommand{\bOursSIndex}{13.84}
\newcommand{\bOursIndexN}{13.33}\newcommand{\bOursSIndexN}{13.84}
\newcommand{\bSecondOpenParams}{114M}
\newcommand{\bSecondOpenIndex}{16.61}
\newcommand{\bLargeOpenLo}{19.32}
\newcommand{\bLargeOpenHi}{27.16}
\newcommand{\bQwenIndex}{22.86}
\newcommand{\bTyQwenIndex}{19.32}
\newcommand{\bOursCpu}{161}
\newcommand{\bOursTimeN}{22.3070}\newcommand{\bOursSTimeN}{72.5650}
\newcommand{\bFastCpuName}{Typhoon ASR Edge}
\newcommand{\bFastCpuParams}{33M}
\newcommand{\bFastCpu}{151}
\newcommand{\bFastCpuIndex}{22.60}
\newcommand{\bFastCpuGflop}{0.8}
\newcommand{\bFastCpuGflopAtt}{1.0}
\newcommand{\bLatCpu}{Intel Xeon Gold 5318Y}
\newcommand{\bOursLatTen}{57}
\newcommand{\bBoLatTen}{433}
\newcommand{\bFastCpuLatTen}{124}
\newcommand{\bOursChunk}{24}
\newcommand{\bPathummaCpu}{75}
\newcommand{\bPathummaTime}{48}
\newcommand{\bBestOpenTvName}{VISAI OpenSpeech}
\newcommand{\bWIn}{82.5}

\newcommand{\fXmin}{5}\newcommand{\fXmax}{10000}\newcommand{\fYmin}{12}\newcommand{\fYmax}{30}\newcommand{\fW}{7.1cm}\newcommand{\fH}{3.7cm}
\newcommand{\fHull}{(763.1476,21.03) (767.1297,20.76) (779.0781,20.50) (798.9896,20.25) (826.8299,20.03) (862.4902,19.84) (905.7283,19.68) (956.0971,19.57) (2685.0895,17.86) (2844.5197,17.79) (3018.8679,17.76) (3203.9024,17.79) (3394.1378,17.86) (3582.8904,17.97) (7437.0701,20.05) (7809.9031,20.21) (8146.7362,20.40) (8430.6042,20.62) (8646.0715,20.87) (8780.7376,21.13) (8826.5561,21.40) (8651.8622,25.29) (8606.9506,25.56) (8474.9498,25.82) (8263.7470,26.07) (7985.4973,26.29) (7655.3308,26.48) (7289.8768,26.64) (6905.8340,26.75) (4795.6271,27.25) (4526.8408,27.32) (4265.4028,27.35) (4019.0636,27.32) (3793.8024,27.25) (3593.9385,27.14) (3422.3693,26.98) (862.4902,22.22) (826.8299,22.03) (798.9896,21.81) (779.0781,21.56) (767.1297,21.30)}
\newcommand{\fHullLabel}{\node[hlab, anchor=north east, align=right] at (axis cs:9523.8,17.46) {D--H, L, M: Whisper and\\Qwen3-ASR fine-tunes,\\autoregressive};}
\newcommand{\fArTimeLo}{1{,}075}\newcommand{\fArTimeHi}{6{,}266}
\newcommand{\fBoxes}{\node[lbx] at (axis cs:133.333,13.48) {A}; \node[lbx] at (axis cs:450.000,14.74) {B}; \node[lbx] at (axis cs:48.281,16.61) {C}; \node[lbx] at (axis cs:3018.868,19.32) {D}; \node[lbx] at (axis cs:4197.761,20.40) {E}; \node[lbx] at (axis cs:1074.948,21.03) {F}; \node[lbx] at (axis cs:3430.859,21.31) {G}; \node[lbx] at (axis cs:6266.319,21.40) {H}; \node[lbx] at (axis cs:23.871,22.60) {I}; \node[lbx] at (axis cs:48.011,23.74) {J}; \node[lbx] at (axis cs:28.590,24.21) {K}; \node[lbx] at (axis cs:6142.297,25.29) {L}; \node[lbx] at (axis cs:4265.403,25.79) {M}; \node[lbx] at (axis cs:174.358,26.71) {N}; \node[lbx] at (axis cs:561.999,27.16) {O}; \draw[-{Stealth[length=3pt]}, black!60] (axis cs:44.947,28.4) -- (axis cs:44.947,29.85); \node[lbx] at (axis cs:44.947,27.6) {P};}
\newcommand{\fRows}{\lbox{A} & VISAI OpenSpeech & 337M & 13.48 & 133$^{\P}$ \\
\lbox{B} & VISAI OpenSpeech, stream & 337M & 14.74 & 450$^{\P}$ \\
\lbox{C} & Pathumma FastConformer & 114M & 16.61 & 48 \\
\lbox{D} & Typhoon Qwen-ASR 1.7B & 1.7B & 19.32 & 3{,}019 \\
\lbox{E} & Typhoon Whisper turbo & 809M & 20.40 & 4{,}198 \\
\lbox{F} & Typhoon Qwen-ASR 0.6B & 0.6B & 21.03 & 1{,}075 \\
\lbox{G} & Typhoon Whisper medium & 769M & 21.31 & 3{,}431 \\
\lbox{H} & Typhoon Whisper L-v3 & 1.55B & 21.40 & 6{,}266 \\
\lbox{I} & Typhoon ASR Edge & 33M & 22.60 & 24 \\
\lbox{J} & Typhoon ASR Realtime & 114M & 23.74 & 48 \\
\lbox{K} & Typhoon ASR Edge, stream & 33M & 24.21 & 29 \\
\lbox{L} & Thonburian Whisper L-v3 & 1.55B & 25.29 & 6{,}142 \\
\lbox{M} & Thonburian distil L-v3 & 756M & 25.79 & 4{,}265 \\
\lbox{N} & Typhoon Nemotron 0.6B & 0.6B & 26.71 & 174 \\
\lbox{O} & Rumble-2-Flash & 0.6B & 27.16 & 562 \\
\lbox{P} & MaprangSTT & 61M & 42.99 & 45 \\}
\newcommand{\fOurs}{\ostar & \textbf{50M, whole clip} & \nServed & \best{13.33} & 22.3 \\
\ostar & \textbf{50M, stream} & \nServed & 13.84 & 72.6 \\
\ostarq & \textbf{50M int8, whole clip}$^{\S}$ & \nServed & \oCerQ & \best{\oTimeQ} \\
\ostarq & \textbf{50M int8, stream}$^{\S}$ & \nServed & \oCerQS & \oTimeQS \\}
\newcommand{\fNote}{Model P lies above the plotted CER range.}

\newsavebox{\fTab}
\shorttitle{\modelname{}}

\title{\modelname{}: A Syllable-Rate Speech Recognizer\\for Thai and English}

\author{\begin{tabular}[t]{@{}l@{\hspace{0.8em}}l@{\hspace{0.8em}}l@{}}
Pakorn Nathong & Phatrasek Jirabovonvisut & Chompakorn Chaksangchaichot \\
\normalfont Paxa Labs & \normalfont Paxa Labs & \normalfont VISAI AI \\
\normalfont\footnotesize\texttt{pakorn@bd.paxalabs.com} & \normalfont\footnotesize\texttt{yoyo@bd.paxalabs.com} &
\normalfont\footnotesize\texttt{chompakornc\_pro@vistec.ac.th}
\end{tabular}}

\begin{document}

\maketitle
\thispagestyle{paxafirst}
\pagestyle{paxa}

\begin{abstract}
We introduce \modelname{}, a \nServed{}-parameter speech recognizer for Thai and English built to answer two questions: how
little computation an accurate recognizer needs, and how a small recognizer can learn from a large one. On a
public Thai benchmark, multilingual fine-tunes of 0.6B to 1.7B parameters are less accurate than
FastConformer models of \bSecondOpenParams{} and \bBestOpenParams{} parameters trained on Thai, and far slower on a
CPU. \modelname{} spends its computation
per syllable: a shallow encoder at 50 frames per second predicts phones and places syllable boundaries, a deeper
encoder runs once per syllable, about \slotRate{} times per second, and a CTC decoder writes the characters.
In training, distillation heads at both rates match intermediate layers of the Qwen3-ASR audio encoder, and all
text is learned from transcripts. On six public Thai test sets, the benchmark scores
\modelname{} at a weighted character error rate of \bOursIndex{}, the lowest of the open models, against
\bBestOpenIndex{} for the \bBestOpenParams{}-parameter \bBestOpenName{}. It costs \gflopWhole{} GFLOP per second of audio, and the benchmark times its released code at
\bOursCpu{} times real time on 8 CPU threads, the fastest of the open models; our CPU engine with int8
weights reaches \oSpdQB{} on the same scale. Against a CTC recognizer of equal size and
training data at 25 frames per second, it lowers the error rate by \ph{13}\% relative with
\ph{39}\% less computation. We release its weights and inference code.

\vspace{7pt}\noindent\modelbadge
\end{abstract}

\begin{figure}[h]
\centering
\sbox{\fTab}{\tiny\setlength{\tabcolsep}{1.2pt}\renewcommand{\arraystretch}{0.8}%
\begin{tabular}{@{}clrrr@{}}
\toprule
 & Model & Params & CER\lowerbetter & Time\lowerbetter \\
\midrule
\fRows
\midrule
\fOurs
\bottomrule
\end{tabular}}%
\typeout{FIGONE table \the\wd\fTab, text \the\textwidth}%
\begin{minipage}[c]{\dimexpr\textwidth-\wd\fTab-0.8em\relax}
\begin{tikzpicture}
\begin{axis}[scale only axis, width=\fW, height=\fH, xmode=log,
  xmin=\fXmin, xmax=\fXmax, ymin=\fYmin, ymax=\fYmax,
  log ticks with fixed point, xtick={10,100,1000,10000},
  xlabel={Seconds per hour of audio, 8 CPU threads (log)},
  ylabel={Weighted Thai CER (\%)},
  label style={font=\footnotesize}, tick label style={font=\scriptsize},
  grid=major, grid style={black!7}, clip=false]
\addplot[draw=black!50, fill=black!4, line width=0.6pt] coordinates {\fHull} -- cycle;
\fHullLabel
\fBoxes
\addplot[overlay, color=ours, line width=1pt, mark=fstar] coordinates {(\bOursSTimeN,\bOursSIndexN) (\bOursTimeN,\bOursIndexN)};
\addplot[overlay, color=ours, line width=1pt, mark=fstarq] coordinates {(\oTimeQSN,\oCerQSN) (\oTimeQN,\oCerQN)};
\end{axis}
\end{tikzpicture}
\end{minipage}\hfill
\begin{minipage}[c]{\wd\fTab}\usebox{\fTab}\end{minipage}
\caption{Weighted Thai CER on the public Thai benchmark~\citep{thaiboard} against the time to transcribe an hour of audio on 8 CPU
threads; lower left is better. Filled stars: \modelname{} as the benchmark scores and times it; open stars: our CPU
engine with int8 weights; each pair joins the whole clip and the stream. $^{\S}$Timed by us, scaled to the
benchmark's CPU (Section~\ref{sec:res-rq1}). $^{\P}$Through the model's own server. \fNote{}}
\label{fig:teaser}
\end{figure}

\section{Introduction}
\label{sec:intro}

A recognizer that runs on a few CPU threads can transcribe speech where it is recorded, at little cost and
without an accelerator. For Thai, the public Thai ASR benchmark~\citep{thaiboard} shows that size does not buy
accuracy. Apart from the model we present, its most accurate open models are FastConformer models trained on
Thai: \bBestOpenName{}~\citep{visaiopenspeech}, with \bBestOpenParams{} parameters and an attention decoder, at a
weighted character error rate (CER) of \bBestOpenIndex{}, and a \bSecondOpenParams{}-parameter
transducer~\citep{pathumma} at \bSecondOpenIndex{}, while open models of 0.6 to 1.7 billion parameters reach
\bLargeOpenLo{} to \bLargeOpenHi{}. On 8 CPU threads the \bSecondOpenParams{} transducer transcribes an hour of audio in \bPathummaTime{} seconds, where the fine-tunes of large multilingual recognizers
take \fArTimeLo{} to \fArTimeHi{} seconds (Figure~\ref{fig:teaser}). This report studies how a small recognizer can
be both more accurate and faster, through two research questions.

\paragraph{RQ1: How can a recognizer spend as little computation as possible and stay accurate?} The cost of a
Transformer encoder is set by its width, its depth and the rate at which it runs. Frame-rate encoders run their
full depth 12.5 to 50 times per second~\citep{conformer,fastconformer,whisper}. Zipformer~\citep{zipformer} runs
its middle layers at lower fixed rates, and continuous integrate-and-fire~\citep{cif,paraformer} and CTC
compression~\citep{ctccompress} lower the rate to that of the output tokens. Speech has a slower unit of its own.
A Thai syllable is an initial consonant or cluster, a vowel, an optional final consonant and a tone; it lasts
about 200\,ms and is written as one unit of the script, so the syllable is a unit of both the phones and the
text. English syllables can be marked by a rule on the phone sequence, so one unit serves both languages. We let
the speech set the rate: a shallow encoder recognizes phones and places syllable boundaries at the frame rate,
and a deep encoder runs once per syllable.

\paragraph{RQ2: How can a small recognizer learn from a large one?} Large multilingual recognizers are trained on far
more speech than any single-language corpus holds. The audio encoder of Qwen3-ASR~\citep{qwen3asr} was
pretrained on about 40 million hours of pseudo-labelled speech, mostly Chinese and English, about a thousand
times the 41,753 hours of Thai and English used in this work. On Thai, its 1.7B system reaches \bQwenIndex{}
and a Thai fine-tune of the same network~\citep{typhoonasr} reaches \bTyQwenIndex{},
both behind the \bSecondOpenParams{} transducer. A small student can learn from such a teacher through its transcripts,
as Distil-Whisper~\citep{distilwhisper} does, or through its intermediate representations, as
DistilHuBERT~\citep{distilhubert} does for a self-supervised teacher. We take the second route and keep the
teacher's text out of training: the student matches the layers of the teacher's encoder and learns every
character from transcripts, as self-supervised pretraining learns representations from audio and the mapping to
text from transcripts of the target language~\citep{wav2vec2,xlsr}.

We present \modelname{}\footnote{On the name, see Appendix~\ref{app:name}.}, a \nServed{}-parameter recognizer for
Thai and English from Paxa Labs that answers both questions in one model (Figure~\ref{fig:model}). A 50\,Hz frame encoder with a
phone CTC head places a boundary at the end of every syllable, the frames of each syllable are pooled into one
vector, a syllable encoder that holds 63\% of the parameters runs once per syllable, and a character
CTC decoder writes Thai and Latin text with a time span for every syllable. In the first part of training,
distillation heads map the frame encoder's states and the syllable encoder's vectors to layers of the Qwen3-ASR
audio encoder.

On the benchmark's six Thai test sets, \modelname{} reaches a weighted CER of \bOursIndex{}, against
\bTyQwenIndex{} for the Thai fine-tune of the teacher's network and \bBestOpenIndex{} for \bBestOpenName{}, the
best other open model, with 3\% of the parameters of the teacher's system and 15\% of those of \bBestOpenName{}.
It costs \gflopWhole{} GFLOP per second of audio. The benchmark times its released code at \bOursCpu{} times real
time on 8 CPU threads, the fastest of the open models, ahead of the \bFastCpuParams{}-parameter \bFastCpuName{} at
\bFastCpu{}; our CPU engine runs it at \oSpdB{} with fp32 weights and \oSpdQB{} with int8 weights on the same scale.
Our contributions are:
\begin{itemize}
\item \textbf{Syllable-rate recognition (RQ1).} A frame encoder recognizes phones and places syllable
boundaries, and a deep encoder runs once per syllable with targets for every syllable, so that 63\% of the
parameters take 14\% of the computation (Section~\ref{sec:syllable}).
\item \textbf{Distillation across rates (RQ2).} A student trained from random initialization matches a 12.5\,Hz
teacher encoder at its frame rate and at its syllable rate, and learns all of its text from transcripts
(Section~\ref{sec:distill}).
\item \textbf{An evaluation and a release.} \modelname{} against every open Thai model on a public benchmark, in
accuracy and CPU speed, with ablations that isolate the syllable rate and the distillation; and its weights in
fp32, bf16 and int8 with its inference code (Section~\ref{sec:exp}).
\end{itemize}
Section~\ref{sec:method} describes \modelname{}, Section~\ref{sec:exp} the experiments, and
Section~\ref{sec:conclusion} concludes.

\section{\modelname{}}
\label{sec:method}

\begin{figure}[t]
\centering
\begin{minipage}[b]{0.49\textwidth}
\centering
\begin{tikzpicture}[
  font=\scriptsize,
  box/.style={draw, rounded corners=2pt, align=center, minimum width=3.9cm, minimum height=0.48cm, inner sep=1.5pt},
  tch/.style={draw, dashed, rounded corners=2pt, align=center, minimum width=1.55cm, inner sep=2pt},
  arr/.style={-{Stealth[length=3.5pt]}},
  cp/.style={-{Stealth[length=3.5pt]}, dashed},
  node distance=0.22cm]
\node[box] (mel) {Log-mel features, 100\,Hz};
\node[box, below=of mel] (front) {Front end: strided convolutions};
\node[box, below=of front, fill=blue!6] (fenc) {Frame encoder, 50\,Hz};
\node[box, below=of fenc] (cut) {Syllable boundaries\\[-1pt]{\tiny phone head (training), boundary classifier (inference)}};
\node[box, below=of cut] (pool) {Pooling: one vector per syllable};
\node[box, below=of pool, fill=orange!10] (senc) {Syllable encoder, about \slotRate{}\,Hz};
\node[box, below=of senc] (dec) {Character decoder, CTC};
\node[box, below=of dec] (out) {Text, a time span per syllable};
\node[tch, right=0.3cm of fenc] (t1) {Teacher\\layers 8, 16};
\node[tch, right=0.3cm of senc] (t2) {Teacher\\layer 24};
\foreach \a/\b in {mel/front, front/fenc, fenc/cut, cut/pool, pool/senc, senc/dec, dec/out} \draw[arr] (\a) -- (\b);
\draw[cp] (fenc) -- (t1);
\draw[cp] (senc) -- (t2);
\end{tikzpicture}

{\small (a) The model}
\end{minipage}\hfill
\begin{minipage}[b]{0.49\textwidth}
\centering
\begin{tikzpicture}[font=\scriptsize, x=0.2cm, y=0.5cm]
\foreach \i in {0,...,23} \draw[fill=blue!6] (\i,0) rectangle ++(1,0.8);
\node[anchor=south west, inner sep=1pt] at (0,0.85) {frame states, 50\,Hz};
\foreach \j in {0,...,5} \draw[fill=black!8] (4*\j,2.2) rectangle ++(4,0.8);
\node[anchor=south west, inner sep=1pt] at (0,3.05) {teacher layers 8 and 16, 12.5\,Hz};
\foreach \j in {0,...,5} \draw[-{Stealth[length=3pt]}, dashed] (4*\j+2,1.5) -- (4*\j+2,2.15);
\draw[fill=orange!10] (0,-2) rectangle ++(7,0.8); \node at (3.5,-1.6) {syllable 1};
\draw[fill=orange!10] (7,-2) rectangle ++(9,0.8); \node at (11.5,-1.6) {syllable 2};
\draw[fill=orange!10] (16,-2) rectangle ++(8,0.8); \node at (20,-1.6) {syllable 3};
\foreach \a in {0,7,16,24} \draw[densely dotted] (\a,-1.2) -- (\a,0);
\foreach \a/\b in {0/7,7/16,16/24} \draw[decorate, decoration={brace, mirror, amplitude=3pt}] (\a+0.1,-2.15) -- (\b-0.1,-2.15);
\node[anchor=north, align=center] at (12,-2.55) {each syllable vector $\rightarrow$ teacher layer 24\\averaged over the syllable's span};
\end{tikzpicture}

{\small (b) Distillation across rates}
\end{minipage}
\caption{(a) \modelname{}. The frame encoder (blue) runs at 50\,Hz and the syllable encoder (orange) once per
syllable. Dashed boxes and arrows exist in training only: distillation heads to the layers of the teacher's
audio encoder, used for the first 20{,}000 hours of training audio. (b) Every four frame states are averaged onto one
12.5\,Hz vector of the teacher's layers 8 and 16; every syllable vector, whose segment has a variable length, is
matched to the teacher's layer 24 averaged over the same span of audio.}
\label{fig:model}
\end{figure}
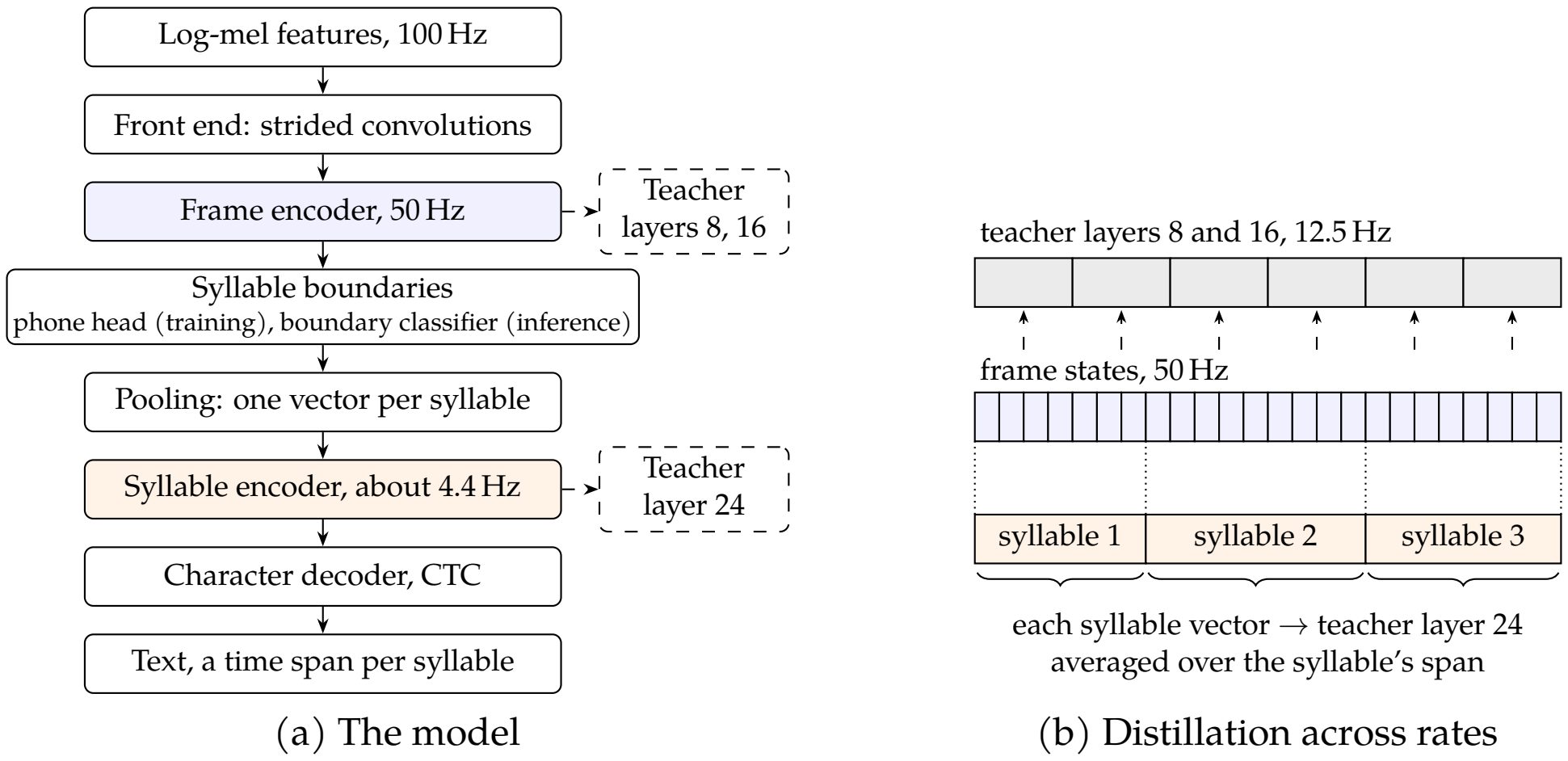

\modelname{} has five parts (Figure~\ref{fig:model}a). Let $\mathbf{x}$ be 128 log-mel features at 100\,Hz. A
front end of two strided convolutions and a frame encoder $F$ of $L_f$ Transformer blocks produce frame states
$\mathbf{h}_{1:T} = F(\mathbf{x})$ at 50\,Hz. Syllable boundaries $b_1 < \dots < b_K$ cut the frames into
syllable segments $S_k = (b_{k-1}, b_k]$: in training a phone head on $\mathbf{h}_t$, trained on phone targets from a
grapheme-to-phoneme (G2P) frontend, places them, and at inference a small boundary classifier does. Pooling maps the frames
of each segment to one vector $\mathbf{u}_k$, a syllable encoder $G$ of $L_s$ blocks maps the sequence to
syllable vectors $\mathbf{z}_{1:K} = G(\mathbf{u}_{1:K})$, and a character decoder writes the text with CTC.
Training minimises
\begin{equation}
\mathcal{L} = \mathcal{L}_{\text{chr}} + \mathcal{L}_{\text{ph}} + \mathcal{L}_{\text{syl}}
+ \mathbb{1}[\,h < 20{,}000\,]\,\mathcal{L}_{\text{dist}},
\label{eq:loss}
\end{equation}
the character CTC, the phone CTC, the syllable-level targets (Section~\ref{sec:syllable}) and the distillation
loss (Section~\ref{sec:distill}), each summed over the frames or segments of a clip, where $h$ is the hours of
audio trained on so far. Every text target comes
from the transcripts; the teacher supplies only $\mathcal{L}_{\text{dist}}$.

\subsection{Syllable-Rate Recognition}
\label{sec:syllable}

\paragraph{Phones and syllable boundaries.} The phone head is a CTC layer~\citep{ctc} over the phones of Thai and
English, each language with its own phone tokens. Every syllable ends on a closing token: its tone in Thai, and in
English a token placed by a syllabification rule on the phone sequence. The G2P frontend that supplies the
phone targets is used in training only. Let $\hat{\pi}_t$ be the most likely token of frame
$t$ after the blank logit is lowered by a fixed offset, and let $\mathcal{C}$ be the closing tokens. A syllable
ends at every frame where the prediction closes a syllable and changes:
\begin{equation}
\mathcal{B} = \{\, t : \hat{\pi}_t \in \mathcal{C},\ \hat{\pi}_t \neq \hat{\pi}_{t+1} \,\}.
\label{eq:boundary}
\end{equation}
The model trains on its own boundaries. At each step the segments are cut from the current predictions of the
phone head, and each syllable of the transcript goes to the segment that holds its first phone on the best CTC
path of the transcript's phones. A segment therefore holds zero, one or two syllables in training, as it does at
inference.

\paragraph{Computing once per syllable.} Pooling attends over the frames of a segment with learned queries and
adds an embedding of the segment's duration. The syllable encoder then runs over the syllable vectors, in which
every syllable attends to every other; in Thai speech it processes about \slotRate{} vectors per second. Training
gives every syllable its own targets ($\mathcal{L}_{\text{syl}}$): the number of syllables its segment holds, the
spelling of its first and second syllable among the 8{,}000 most frequent Thai syllable spellings, and the
onset, vowel, final and tone of each. On a Thai line with English words, the Thai syllables keep these targets
and the English words are learned through their phones and characters.

\paragraph{Writing characters.} The character decoder expands each syllable vector $\mathbf{z}_k$ into
$n_k = 6 + 2\lfloor |S_k|/12 \rfloor$ positions, so that a long segment has room for its characters, runs two
Transformer blocks over the expanded sequence and writes Thai script, the Latin letters, the space and the
apostrophe with CTC. The decoder has no vocabulary: any word, a rare Thai name or an English word inside a Thai
line, is written character by character. The boundaries decide where the computation is spent and which
positions carry the characters of a syllable, not which words can be written.

\paragraph{Where the computation goes.} Table~\ref{tab:arch} counts the parameters and the computation of each
part. The syllable encoder holds 63\% of the parameters of \modelname{} and takes 14\% of its
computation; the same encoder would cost 0.79 GFLOP per second at 12.5\,Hz and 3.17 at 50\,Hz. The frame
encoder, which must run at the frame rate to place the boundaries, takes 70\%. The syllable rate
therefore decouples the size of the deep encoder from its cost, and the cost of the whole model is set by the
frame encoder.

\begin{table}[t]
\centering
\caption{Parts of \modelname{}: the rate at which each runs, its shape (blocks $\times$ width), parameters, and
computation per second of audio on whole clips (GFLOP, attention scores excluded). Training places the syllable boundaries with a phone head on G2P-derived
phone targets, inference with the boundary classifier, so the phone head is not listed.}
\label{tab:arch}
\vspace{4pt}
\small
\setlength{\tabcolsep}{3pt}
\begin{tabular}{@{}llrrr@{}}
\toprule
Part & Runs at & Shape & Params & GFLOP \\
\midrule
Front end & 50\,Hz & & \nFront{} & 0.10 \\
Frame encoder & 50\,Hz & 8 $\times$ 384 & \nFrameNet{} & 1.42 \\
Boundary classifier & 50\,Hz & & \nCut{} & 0.13 \\
Pooling & per syllable & & \nPool{} & 0.01 \\
Syllable encoder & per syllable & 10 $\times$ 512 & \nBody{} & 0.28 \\
Character decoder & per syllable & 2 $\times$ 256 & \nLetters{} & 0.09 \\
\midrule
Total & & & \nServed{} & \gflopWhole{} \\
\bottomrule
\end{tabular}
\end{table}

\paragraph{Streaming.} As a stream, the model reads 640\,ms chunks with chunked attention. The frame encoder reads
each chunk when it arrives and again with the next chunk, over the stored states of the 12 chunks before it, and
the boundaries of a chunk are placed once its states are final. A syllable's text is therefore final 640 to
1{,}280\,ms after its audio ends. Because the syllable encoder rereads the recent syllables at every step, a stream
costs \gflopStream{} GFLOP per second of audio, against \gflopWhole{} on whole clips. Half of the training steps use
chunked attention, so one set of weights serves both whole clips and streams.

\subsection{Distillation Across Rates}
\label{sec:distill}

The teacher is the audio encoder of Qwen3-ASR-1.7B~\citep{qwen3asr}: 24 Transformer layers, 1{,}024 wide, one
vector every 80\,ms, frozen. The student starts from random weights and holds none of the teacher's weights.
Linear distillation heads, used in training only, map the student to the teacher at both of its rates
(Figure~\ref{fig:model}b). At the frame rate, two heads map the last frame state to the teacher's layers 8 and
16, with every four frame states averaged onto one teacher vector. At the syllable rate, one head maps each
syllable vector to the teacher's layer 24 averaged over the span of its segment, so that every syllable is
matched to the teacher's representation of the same stretch of audio. With $\bar{\mathbf{h}}_j$ the average of
the four frame states under teacher vector $j$ and $\bar{\mathbf{t}}^{(24)}_{S_k}$ the teacher's layer 24
averaged over segment $k$,
\begin{equation}
\mathcal{L}_{\text{dist}} = \sum_{\ell \in \{8, 16\}} \sum_j d\big(W_\ell \bar{\mathbf{h}}_j,\ \mathbf{t}^{(\ell)}_j\big)
+ \sum_k d\big(W_{24} \mathbf{z}_k,\ \bar{\mathbf{t}}^{(24)}_{S_k}\big),
\label{eq:dist}
\end{equation}
where $d(\mathbf{a}, \mathbf{b}) = \tfrac{1}{D}\lVert \mathbf{a} - \mathbf{b} \rVert_1 + 1 - \cos(\mathbf{a},
\mathbf{b})$ is the mean absolute difference plus the cosine distance, $D$ is the teacher's width, and every
teacher vector is normalised per dimension. The heads extend the
layer-wise prediction of DistilHuBERT~\citep{distilhubert} to a student that runs at two rates, one of them set
by the speech. Distillation is used for the first 20{,}000 hours of training audio and then switched off, while the
transcript losses train the model throughout; the teacher's text is never used.

\subsection{Training Stages and Release}
\label{sec:stages}

After the main stage, a finish at a lower learning rate trains on a curated subset of the data. A last stage
optimises the error rate directly with GRPO~\citep{grpo} over transcripts sampled from the model's own CTC
output: for each clip, eight transcripts are drawn by sampling a token at every decoder position, each is
rewarded with one minus its error against the reference, and the advantages are normalised within the clip. The
frame encoder stays fixed in this stage, so the boundaries and the time spans stay as trained. At inference the
boundaries come from a small classifier on each pair of adjacent frame states, trained to reproduce the phone
head's boundaries, in place of the phone head. The int8 model quantizes the linear layers with
per-channel weight scales and per-row activation scales computed on the fly; the boundary classifier, the
convolutions, the attention scores and the norms stay in fp32.

\section{Experimental Setup and Evaluation}
\label{sec:exp}

\subsection{Setup}
\label{sec:setup}

\paragraph{Training data.} The training data holds 41,753 hours of transcribed Thai and English speech from public
corpora and proprietary sources. The public corpora are GigaSpeech~2~\citep{gigaspeech2},
YODAS~\citep{yodas}, LOTUSDIS~\citep{lotusdis}, Typhoon Isan~\citep{typhoonisan} and FLEURS~\citep{fleurs} for
Thai, and SPGISpeech~\citep{spgispeech}, GigaSpeech~\citep{gigaspeech}, People's Speech~\citep{peoplesspeech},
VoxPopuli~\citep{voxpopuli}, LibriHeavy~\citep{libriheavy}, AMI~\citep{ami}, CS-Dialogue~\citep{csdialogue} and
FLEURS for English, each through its training split. We remove every test and development clip of the benchmark
from training, along with any training clip whose transcript matches one of them. The data does contain the training splits of four of the five corpora behind the benchmark's six
Thai test groups: GigaSpeech~2, LOTUSDIS (other meetings, recorded on the same close and far microphones), Typhoon
Isan and FLEURS. The benchmark flags such models on the affected sets~\citep{thaiboard}. TVSpeech is the one test
corpus with no training split in our data, and we report it on its own.

\paragraph{Evaluation.} Thai is measured on the benchmark's six test groups (Appendix~\ref{app:sets}): read
speech (FLEURS), the Isan dialect, talk shows (TVSpeech~\citep{tvspeech}), online video (GigaSpeech~2), and
meetings on close and far microphones (LOTUSDIS). CER is computed after the benchmark's normalisation of both
sides to the spoken form, and the index weights the groups as the benchmark does. English is measured by word
error rate (WER) on FLEURS English, LibriSpeech~\citep{librispeech} test-clean and test-other, and the VoxPopuli
English test set as the Open ASR Leaderboard uses it, and code-switched speech by CER on the 4{,}298 Thai lines that
hold English words in the benchmark's TVSpeech, FLEURS and meeting test sets. Differences between
our runs are given with 95\% confidence intervals from a paired bootstrap over test clips~\citep{bisani}.
Decoding is greedy.

\paragraph{Baselines and speed.} We compare against every open model and the leading hosted systems on the
benchmark as of December 2026, all scored by its maintainers with the same pipeline, \modelname{} included. The
open models are \bBestOpenName{}~\citep{visaiopenspeech}, Pathumma FastConformer~\citep{pathumma}, the Typhoon
models~\citep{typhoonasr,typhoonasredge}, Thonburian Whisper~\citep{thonburian}, Lomasub-open~\citep{lomasubopen},
OpenThai2.0 ASR~\citep{openthaiasr}, Rumble-2-Flash and MaprangSTT. We are among the benchmark's maintainers, so we
release the evaluation script for anyone to rescore the public sets. Speed is the inverse real-time factor
(seconds of audio per second), which the benchmark measures with each model's released code on an NVIDIA V100 and
on 8 threads of an Intel Core i9-12900K; it also measures the latency of one clip at a time on 8 cores of an
\bLatCpu{}. Since wall-clock speed also depends on the inference code, we also report the computation per second of
audio. The benchmark times the released PyTorch code of \modelname{} on the CPU. We also time our own CPU engine,
and the released weights on a V100, beside Pathumma FastConformer as a reference: on 8 cores of an Intel Core
Ultra 9 285K and on a V100, each with its own inference code at its fastest setting, on clips drawn evenly from the
benchmark's test sets so that their lengths follow the benchmark's, and we scale the times by Pathumma's speed on
the benchmark. The engine serves 8 clips or 8 live streams at once.

\paragraph{Training.} \modelname{} trains on one NVIDIA RTX~5090 on \oHoursAll{} hours of audio across its three
stages. Each ablation changes one part of the model and is trained only through the distillation phase, the
first 20{,}000 hours, with everything else as in the full run. Each is a single run, so we give 95\% confidence
intervals from resampling the test clips.

\subsection{Main Results}
\label{sec:main}

Table~\ref{tab:board} compares \modelname{} with every open model on the benchmark. It has the lowest index of the
open models, with a seventh of the parameters of the next, \bBestOpenName{}. \bBestOpenName{} is ahead on
every group but the close-microphone meetings, where \modelname{} leads and which carry a quarter of the index. Most of the index (\bWIn\%) comes from groups whose training corpora are in our data; on
TVSpeech, the one group whose corpus is not, \modelname{} is second to \bBestOpenTvName{}. Each training stage
lowers the index in our scoring: \oStageMain{} after the main stage, \oStageFinish{} after the finish on curated
data, and \oCer{} after GRPO.

\begin{table}[t]
\centering
\caption{CER (\%) on the six Thai test groups of the benchmark and its weighted index; lower is better. TV: TVSpeech; GS2:
GigaSpeech~2; Close and Far: the meetings on close and far microphones. Bold marks the best value of each column
among the open-weight models; below them, the three best hosted systems. $^{\dagger}$The teacher.
$^{\ddagger}$A hosted service of Paxa Labs.}
\label{tab:board}
\vspace{4pt}
\footnotesize
\setlength{\tabcolsep}{3pt}
\begin{tabular}{@{}llrrrrrrr@{}}
\toprule
 & & \multicolumn{6}{c}{CER by test group\lowerbetter} & \\
\cmidrule(lr){3-8}
System & Params & FLEURS & Isan & TV & GS2 & Close & Far & Index\lowerbetter \\
\midrule
\modelname{} & \nServed{} & 7.3 & 5.5 & 5.3 & 10.3 & \best{16.6} & 45.5 & \best{13.33} \\
\modelname{}, streaming & \nServed{} & 7.8 & 6.8 & 5.7 & 10.6 & 16.8 & 45.8 & 13.84 \\
\midrule
VISAI OpenSpeech & 337M & 6.6 & \best{4.8} & \best{4.7} & \best{9.5} & 19.9 & \best{43.1} & 13.48 \\
VISAI OpenSpeech Streaming & 337M & 7.6 & 6.5 & 6.1 & 11.1 & 20.1 & 45.9 & 14.74 \\
Pathumma FastConformer-RNNT L & 114M & \best{6.1} & 8.0 & 7.7 & 13.0 & 22.0 & 53.6 & 16.61 \\
Typhoon Qwen-ASR 1.7B-ctx & 1.7B & 6.3 & 20.5 & 6.0 & 11.4 & 24.3 & 61.9 & 19.32 \\
Typhoon Whisper turbo & 809M & 7.9 & 20.2 & 6.4 & 12.1 & 25.2 & 66.5 & 20.40 \\
Typhoon Qwen-ASR 0.6B-ctx & 0.6B & 7.3 & 23.7 & 6.7 & 12.3 & 25.6 & 66.6 & 21.03 \\
Lomasub-open & 166M & 8.7 & 18.7 & 5.5 & 11.6 & 25.7 & 76.0 & 21.14 \\
Typhoon Whisper medium & 769M & 9.5 & 17.0 & 7.1 & 12.0 & 25.8 & 75.5 & 21.31 \\
Typhoon Whisper large-v3 & 1.55B & 7.4 & 12.2 & 5.7 & 12.1 & 27.6 & 84.5 & 21.40 \\
Typhoon ASR Edge & 33M & 8.6 & 17.4 & 8.3 & 13.4 & 30.2 & 73.8 & 22.60 \\
OpenThai2.0 ASR Streaming & 0.6B & 9.0 & 34.3 & 12.9 & 15.5 & 24.9 & 56.9 & 23.38 \\
Typhoon ASR Realtime & 114M & 8.9 & 27.2 & 8.2 & 14.0 & 28.9 & 72.3 & 23.74 \\
Typhoon ASR Edge Streaming & 33M & 9.3 & 21.3 & 9.9 & 14.5 & 30.2 & 77.7 & 24.21 \\
Thonburian Whisper large-v3 & 1.55B & 7.0 & 27.5 & 12.3 & 16.3 & 29.5 & 77.2 & 25.29 \\
Thonburian Whisper distil L & 756M & 7.3 & 27.5 & 11.2 & 15.0 & 30.9 & 82.6 & 25.79 \\
Typhoon Nemotron 0.6B & 0.6B & 11.5 & 34.1 & 10.5 & 16.3 & 31.1 & 74.0 & 26.71 \\
Rumble-2-Flash & 0.6B & 8.0 & 32.8 & 10.6 & 15.7 & 32.4 & 83.2 & 27.16 \\
MaprangSTT & 61M & 13.8 & 16.1 & 38.7 & 39.8 & 60.0 & 97.8 & 42.99 \\
\midrule
MAI-Transcribe-2 & -- & 3.9 & 13.1 & 5.2 & 8.6 & 16.2 & 39.7 & 13.00 \\
Paxa STT lite (preview)$^{\ddagger}$ & -- & 4.1 & 13.5 & 4.6 & 8.7 & 17.0 & 43.0 & 13.50 \\
Chinda ASR Pro v2 & -- & 6.6 & 12.2 & 7.2 & 9.0 & 18.2 & 51.4 & 15.34 \\
Qwen3-ASR 1.7B$^{\dagger}$ & 1.7B & 6.5 & 27.4 & 10.1 & 12.0 & 26.3 & 73.2 & 22.86 \\
 
\bottomrule
\end{tabular}
\end{table}

\subsection{RQ1: Efficiency}
\label{sec:res-rq1}

\emph{How much computation does an accurate recognizer need, and what does the syllable rate save?}
Table~\ref{tab:speed} and Figure~\ref{fig:teaser} place \modelname{} among the open models by accuracy and speed.
On the benchmark's 8 CPU threads, its released PyTorch code is the fastest of the open models on whole clips; the
nearest, \bFastCpuName{}, has an index of \bFastCpuIndex{}. One clip at a time on 8 cores of an \bLatCpu{}, the
benchmark measures \bOursLatTen{}\,ms for a 10\,s clip, against \bFastCpuLatTen{}\,ms for \bFastCpuName{} and
\bBoLatTen{}\,ms for \bBestOpenName{} with beam search. Our CPU engine is faster still: on our 8 cores and clips with
the benchmark's lengths, it runs \modelname{} at \oSpdRatio{} times the speed of Pathumma FastConformer with fp32
weights and \oSpdRatioQ{} with int8 weights, at the same accuracy. Table~\ref{tab:speed} puts our timings on the
benchmark's scale: each is multiplied by Pathumma's speed on the benchmark over its speed beside ours
(\bPathummaCpu{} against \oPathMine{} times real time on the CPU). The computation explains only part of the gain over the FastConformer
transducers:
once attention is counted, \modelname{} needs 2.8 GFLOP per second of audio against 3.3 for the FastConformer
models, a factor of 1.2, because its frame encoder runs at four times their frame rate. The rest comes from the
inference code: \bFastCpuName{} needs less computation than \modelname{}, \bFastCpuGflop{} GFLOP per second
(\bFastCpuGflopAtt{} with attention), yet runs slower on the same CPU. On a V100, the released weights read in batches run at \oGpuRatio{} times the speed
of Pathumma FastConformer timed beside them, and with fp16 arithmetic at \oGpuHalf{} times real time on the
benchmark's scale, at the same accuracy.

The rate of the syllable encoder is tested directly (Table~\ref{tab:ablate}). The comparison model runs the same
syllable encoder at a fixed 12.5\,Hz, on frame states pooled four to one, with everything else unchanged. A second
reference is a standard CTC recognizer of the same size: the same frame encoder, pooled two to one, and a deeper
encoder at 25\,Hz that writes characters directly, trained on the same data and steps without the phone head or the
teacher. It separates the recipe from the data.
At 12.5\,Hz the whole model costs \ph{2.6} GFLOP per second of audio against \gflopWhole{}, and \modelname{} lowers
its index by \ph{0.9}\% relative (95\% interval \ph{0.6} to \ph{1.3}\%); the mean development CER of the 12.5\,Hz
model is higher at every evaluation in the last third of training. \modelname{} is better by \ph{1.2} to \ph{8.9}\% on
read and broadcast speech, on the cleaner half of GigaSpeech~2 and on Isan, level on the far microphones and the
noisier half, and worse only on the close-microphone meetings, by \ph{1.6}\%. A step per syllable therefore saves
computation and costs no accuracy.
Against the frame-rate CTC recognizer, \modelname{} lowers the index by \ph{13.0}\% relative (95\% interval
\ph{12.5} to \ph{13.4}\%) with \ph{39}\% less computation, and it is better on every group: by \ph{4.7}\% on the far
microphones to \ph{14.0}\% on TVSpeech, and by \ph{38}\% on Isan. Distillation alone lowers the index by \ph{1.2}\%
(Section~\ref{sec:res-rq2}), so most of this gain comes from the syllable structure and the phone targets that
place it.

\begin{table}[t]
\centering
\caption{Throughput (seconds of audio per second), computation (GFLOP per second of audio, attention scores
excluded; autoregressive and transducer decoders counted at their token rate on TVSpeech) and the index. Bold
marks the best value of each column; --: not measured.}
\label{tab:speed}
\vspace{4pt}
\footnotesize
\setlength{\tabcolsep}{4pt}
\begin{tabular}{@{}lrrrrr@{}}
\toprule
Model & Params & GFLOP\lowerbetter & V100\higherbetter & CPU\higherbetter & Index\lowerbetter \\
\midrule
\modelname{} & \nServed{} & \gflopWhole{} & -- & 161 & \best{13.33} \\
\modelname{}, streaming & \nServed{} & \gflopStream{} & -- & 50 & 13.84 \\
\midrule
\multicolumn{6}{@{}l}{\textit{Timed and scored by us (Section~\ref{sec:res-rq1})}} \\
\modelname{}, fp32 & \nServed{} & \gflopWhole{} & \best{\ph{945}} & \ph{181} & \oCer{} \\
\modelname{}, int8 & \nServed{} & \gflopWhole{} & -- & \best{\ph{394}} & \oCerQ{} \\
\midrule
Pathumma FastConformer-RNNT L & 114M & 3.0 & 404 & 75 & 16.61 \\
Typhoon ASR Realtime & 114M & 3.0 & 386 & 75 & 23.74 \\
VISAI OpenSpeech (own server) & 337M & 8.0 & 240 & 27 & 13.48 \\
OpenThai2.0 ASR Streaming & 0.6B & 16.5 & 189 & -- & 23.38 \\
Typhoon Nemotron 0.6B & 0.6B & 16.5 & 187 & 21 & 26.71 \\
Rumble-2-Flash & 0.6B & 19.0 & 39 & 6.4 & 27.16 \\
Lomasub-open & 166M & 12.1 & 38 & -- & 21.14 \\
Typhoon Whisper turbo & 809M & 85.2 & 29 & 0.9 & 20.40 \\
Thonburian Whisper distil L & 756M & 85.2 & 26 & 0.8 & 25.79 \\
Typhoon Whisper medium & 769M & 52.9 & 21 & 1.0 & 21.31 \\
VISAI OpenSpeech Streaming (own server) & 337M & 7.6 & 16 & 8.0 & 14.74 \\
Typhoon Qwen-ASR 0.6B-ctx & 0.6B & 28.4 & 15 & 3.3 & 21.03 \\
Typhoon Whisper large-v3 & 1.55B & 109.2 & 11 & 0.6 & 21.40 \\
Thonburian Whisper large-v3 & 1.55B & 109.2 & 10 & 0.6 & 25.29 \\
Typhoon Qwen-ASR 1.7B-ctx & 1.7B & 71.9 & 10 & 1.2 & 19.32 \\
Typhoon ASR Edge & 33M & 0.8 & -- & 151 & 22.60 \\
Typhoon ASR Edge Streaming & 33M & 0.8 & -- & 126 & 24.21 \\
MaprangSTT & 61M & \best{0.7} & -- & 80 & 42.99 \\
 
\bottomrule
\end{tabular}
\end{table}

\subsection{RQ2: Learning from a Large Encoder}
\label{sec:res-rq2}

\emph{Does distillation from the teacher's encoder help a small recognizer, and where?} The reference is the same
model trained without distillation heads (Table~\ref{tab:ablate}). It also leaves out the \ph{1.1}\% of clips that train only the
distillation heads in the full recipe. We report the relative reduction in CER on the
noisier and the cleaner half of the GigaSpeech~2 Thai test set, split at the median gap between the loud and the
quiet frames of each clip, and on the
far- and close-microphone meetings, since the teacher was trained on far more varied audio than our data holds.
Distillation lowers the CER on all six test sets, and the index by \ph{1.2}\% relative (95\% interval
\ph{0.8} to \ph{1.5}\%). The gain does not grow with the noise: it is \ph{3.3}\% on the cleaner half of
GigaSpeech~2 against \ph{1.4}\% on the noisier half, and \ph{0.9}\% on the close-microphone meetings against
\ph{0.8}\% on the far ones. Its cost is in training, which takes
\ph{1.9} times as long with the teacher. When the full run switches distillation off, the development CER keeps falling at about its earlier pace on
every set, with no rise at the switch. Without the teacher's text, \modelname{} reads Thai better than
the teacher's own system (\bQwenIndex{}) and its Thai fine-tune (\bTyQwenIndex{}),
with 3\% of their parameters.

\begin{table}[t]
\centering
\caption{Ablations trained on 20{,}000 hours of audio: CER (\%) on the cleaner and noisier halves
of the GigaSpeech~2 Thai test set and on the close- and far-microphone meetings, the index, and GFLOP per second
of audio; one run each, lower is better, and bold marks the best value of each column.}
\label{tab:ablate}
\vspace{4pt}
\footnotesize
\setlength{\tabcolsep}{4pt}
\begin{tabular}{@{}lrrrrrr@{}}
\toprule
 & \multicolumn{2}{c}{GigaSpeech 2} & \multicolumn{2}{c}{Meetings} & & \\
\cmidrule(lr){2-3}\cmidrule(lr){4-5}
Model & Cleaner & Noisier & Close & Far & Index\lowerbetter & GFLOP\lowerbetter \\
\midrule
\modelname{} & \best{\ph{10.8}} & \ph{18.7} & \ph{25.6} & \best{\ph{57.8}} & \best{\ph{19.7}} & \best{\gflopWhole{}} \\
\quad without distillation (RQ2) & \ph{11.2} & \ph{19.0} & \ph{25.8} & \ph{58.2} & \ph{19.9} & \best{\gflopWhole{}} \\
\quad syllable encoder at 12.5\,Hz (RQ1) & \ph{10.9} & \best{\ph{18.5}} & \best{\ph{25.1}} & \ph{57.9} & \ph{19.9} & \ph{2.6} \\
Frame-rate CTC encoder, same size & \ph{12.2} & \ph{20.6} & \ph{27.8} & \ph{60.6} & \ph{22.6} & \ph{3.3} \\
\bottomrule
\end{tabular}
\end{table}

\subsection{Streaming, English and Code-Switching}
\label{sec:res-stream}

As a stream with 640\,ms chunks, \modelname{} has the lowest index of the open streaming models
(Table~\ref{tab:board}), \bOursSIndex{} against \bOursIndex{} on whole clips. The stream costs the most on Isan and
on FLEURS, and each chunk takes a median of \bOursChunk{}\,ms on the benchmark's 8 \bLatCpu{} cores.
The same weights read English and Thai lines with English words in one pass: the word error rate is \oEnFleurs{} on FLEURS
English, \oLsClean{} and \oLsOther{} on LibriSpeech test-clean and test-other, and \oVox{} on VoxPopuli, on whole
clips; as a stream it is \oEnFleursS{}, \oLsCleanS{}, \oLsOtherS{} and \oVoxS{}. These use the benchmark's text
normalisation; with the Whisper normaliser used for most published English results, the whole-clip rates are
\oEnFleursW{}, \oLsCleanW{}, \oLsOtherW{} and \oVoxW{}. On the 4{,}298 test lines that hold English
words, the CER is \oCsTv{} on TVSpeech, \oCsFleurs{} on FLEURS, and \oCsClose{} and \oCsFar{} on the close and far
meetings, against \oTv{}, \oGFleurs{}, \oGClose{} and \oGFar{} on every line of the same sets: the lines that switch
language are read worse on every set, most of all in read speech.

\subsection{Where the Syllable Boundaries Fail}
\label{sec:res-bound}

The boundaries come from a phone inventory and syllable rules for Thai and English, so they could fail on speech
those rules cover poorly: rare names, loanwords, English words inside Thai, or noisy audio. To measure
this, we assign each transcript syllable to a segment as in training (Section~\ref{sec:syllable}) on up to 600
clips of each public test set: a segment with no syllable is an added boundary, and a segment with two syllables
hides a missed one. On the Thai sets other than the meetings, the phone head misses \ph{0.8} to \ph{2.1}\% of the
syllable boundaries and adds \ph{2.1} to \ph{5.0}\%, so \ph{2.1} to \ph{4.9}\% of segments are empty and \ph{0.7} to
\ph{1.7}\% hold two or more syllables. Meetings are harder, with \ph{4.3}\% missed and \ph{15.3}\% added; on FLEURS
English the figures are \ph{2.0} and \ph{4.1}\%. Thai lines with English words are no worse (\ph{1.3}\% missed and
\ph{5.1}\% added, against \ph{1.3} and \ph{4.4}\% on the other lines). Clips without any boundary error have about
half the CER of the rest (\ph{2.4} against \ph{5.4} on TVSpeech, \ph{10.9} against \ph{37.4} on the meetings), but
they are also the easier clips, so this gap overstates what the boundary errors cost. Words that never occur in the
training transcripts are read far worse. On the Thai test sets other than the meetings they make up \ph{0.12}\% of
the words, as PyThaiNLP's dictionary segmenter divides the text~\citep{phatthiyaphaibun-etal-2023-pythainlp}, and
are mostly foreign names such as Nyiragongo and Plitvice. \modelname{} writes them at a CER of \ph{52.3}, against
\ph{8.5} on the other words; since they hold \ph{0.2}\% of the characters, they add \ph{0.1} points to the CER.

\paragraph{The released boundary classifier.} The release places the boundaries with a small classifier trained to
reproduce the phone head's (Section~\ref{sec:stages}). On the development sets it misses \ph{0.13} to \ph{0.83}\% of
the phone head's boundaries and adds \ph{0.59} to \ph{2.70}\%, and its CER stays within \ph{0.08} of the phone head's
on every set, on whole clips and as a stream. The two errors do not cost the same: a missed boundary merges two
syllables into one segment, which then writes only one of them, while an added boundary only creates a segment that
writes little. Biasing the classifier towards more boundaries therefore helps: moving its final bias from $-1$ to
$+2$ cuts the error it adds on English from \ph{0.98} and \ph{1.31} points to \ph{0.12} and \ph{$-$0.03}, while
GigaSpeech~2 moves by at most \ph{0.06}. The release uses $+1$, chosen on held-out development clips.

\section{Conclusion}
\label{sec:conclusion}

We presented \modelname{}, a recognizer for Thai and English that spends its computation per syllable and learns
its acoustic representations from a large multilingual encoder. For RQ1, a frame encoder that recognizes phones
places a boundary at the end of every syllable, and a syllable encoder that holds 63\% of the parameters
runs about \slotRate{} times per second at 14\% of the computation. For RQ2, distillation heads at the frame
rate and at the syllable rate match a student trained from random initialization to the Qwen3-ASR audio encoder,
while every character is learned from transcripts. On a public Thai benchmark, \modelname{} reaches a weighted CER
of \bOursIndex{}, the lowest of the open models, against \bBestOpenIndex{} for the \bBestOpenParams{}-parameter
\bBestOpenName{}, at \gflopWhole{} GFLOP per second of audio; the benchmark times its released code at \bOursCpu{}
times real time on 8 CPU threads, the fastest of the open models, and our engine with int8 weights reaches
\oSpdQB{} on the same scale.
Distillation lowers the error on every test set, by \ph{1.2}\% relative on the index and most on clean speech,
at nearly twice the training time. Running the syllable encoder once per syllable rather than at 12.5\,Hz saves
\ph{21}\% of the computation and lowers the index by \ph{0.9}\% relative. Against a CTC recognizer of the same size
that writes characters at 25\,Hz, trained on the same audio, the recipe lowers the index by \ph{13}\% relative with
\ph{39}\% less computation. The recipe needs, for each language, a teacher trained on it, transcripts,
and a rule that marks the end of a syllable in its phones. We release its weights in fp32, bf16
and int8 under \licence{} and its inference code under \codelicence{}.

\paragraph{Limitations.} Part of the training data is proprietary, so the training run cannot be repeated
exactly; the released model and evaluation script reproduce the benchmark results. Five of the six Thai test groups come from corpora we
also train on, so our evidence on unfamiliar speech rests on one held-out corpus, TVSpeech. The training
transcripts vary in quality, and we have not measured what the noisier ones cost. The ablations are shorter runs,
and their differences may change over full training. Each is one run, so its intervals cover the choice of test
clips but not the variation between training runs, which may be as large as the gain from distillation; and
distillation is compared at equal hours of training audio, while at equal training time the run without it would
train on nearly twice as much audio. Speed comparisons reflect each system's inference code as
well as its architecture. We help maintain the benchmark we report on, and one of us is the author of \bBestOpenName{}, the strongest
other open model in our comparison. Finally, we train and test on clips of at
most 30\,s, so long recordings remain untested.

\section*{Acknowledgments}
We thank Kunat Pipatanakul for his feedback on the draft of this paper and for insightful discussions during the
early stages of this work.

\bibliography{refs}
\bibliographystyle{colm2026_conference}

\clearpage
\appendix
\section{The Name}
\label{app:name}

\modelname{} is named after Poopey, the office cat of Paxa Labs.

\section{Thai Test Sets}
\label{app:sets}

\begin{table}[h]
\centering
\caption{The Thai test groups of the benchmark~\citep{thaiboard} and their weight in its index.}
\label{tab:sets}
\vspace{4pt}
\small
\begin{tabular}{@{}llrrr@{}}
\toprule
Group & Set & Clips & Hours & Weight (\%) \\
\midrule
FLEURS & FLEURS (th\_th) test & 1{,}021 & 3.42 & 15.0 \\
Isan & Typhoon Thai dialect Isan, test & 499 & 1.29 & 15.0 \\
TVSpeech & TVSpeech test & 570 & 3.75 & 17.5 \\
GigaSpeech2 & GigaSpeech 2, Thai test & 8{,}823 & 10.00 & 17.5 \\
Meeting, close mic & LOTUSDIS test, close mics & 16{,}548 & 7.98 & 25.0 \\
Meeting, far mic & LOTUSDIS test, far mics & 11{,}032 & 5.32 & 10.0 \\
 
\bottomrule
\end{tabular}
\end{table}

\end{document}